\documentclass[conference]{IEEEtran}
\usepackage{times}
\usepackage[numbers]{natbib}
\usepackage{capt-of}
\IEEEoverridecommandlockouts
\usepackage{amsmath,amssymb,graphicx,booktabs,xcolor}
\usepackage[bookmarks=true,hidelinks]{hyperref}
\hypersetup{bookmarksnumbered=true,pdfauthor={Zihao Wang, Xinlei Xu, Shutong Liu, Ruizhe Liu, Ruoqu Chen, Yifan Chen, Haolun Wang, Liu Cao, Mengdi Xu, Yanchao Yang},pdftitle={UViP: Learning Action-Aligned Sensor Utility for Adaptive Visuotactile Manipulation}}

\newcommand{\papertablestyle}{%
  \small
  \renewcommand{\arraystretch}{1.0}%
  \setlength{\tabcolsep}{3pt}%
  \setlength{\heavyrulewidth}{0.08em}%
  \setlength{\lightrulewidth}{0.05em}%
  \setlength{\aboverulesep}{0.4ex}%
  \setlength{\belowrulesep}{0.65ex}%
}

\newcommand{\subhead}[1]{\par\medskip\noindent\textbf{#1}\quad}

\newcommand{\apstyle}{\papertablestyle\renewcommand{\arraystretch}{1.12}}

\newcommand{\researchq}[1]{\hyperlink{result#1.2}{\textbf{Q#1.}}}
\newcounter{question}
\NewDocumentCommand{\experimentheading}{s m}{%
  \par\medskip\noindent
  \IfBooleanTF{#1}{%
    \pdfbookmark[2]{#2}{expsetup}\textbf{#2}%
  }{%
    \stepcounter{question}%
    \pdfbookmark[2]{Q\thequestion. #2}{result\thequestion}%
    \textbf{Q\thequestion.\enspace #2}%
  }%
  \par\nobreak\smallskip\noindent\ignorespaces
}

\newcounter{supp}
\renewcommand{\thesupp}{\Alph{supp}}
\makeatletter
\newcommand{\appendixheading}[1]{%
  \refstepcounter{supp}%
  \def\@currentlabelname{#1}%
  \pdfbookmark[1]{Appendix \thesupp. #1}{appendix-\thesupp}%
  \noindent{\large\bfseries Appendix \thesupp.\quad #1}\par\vspace{8pt}%
}
\makeatother

\begin{document}
\setcounter{topnumber}{4}
\setcounter{totalnumber}{5}
\renewcommand{\topfraction}{0.9}
\renewcommand{\textfraction}{0.1}
\title{UViP: Learning Action-Aligned Sensor Utility for Adaptive Visuotactile Manipulation}
\author{\IEEEauthorblockN{Zihao Wang\textsuperscript{1,4}, Xinlei Xu\textsuperscript{2}, Shutong Liu\textsuperscript{3}, Ruizhe Liu\textsuperscript{4}, Ruoqu Chen\textsuperscript{1}\\[1pt]
Yifan Chen\textsuperscript{1}, Haolun Wang\textsuperscript{4}, Liu Cao\textsuperscript{1}, Mengdi Xu\textsuperscript{1}, Yanchao Yang\textsuperscript{4}}
\IEEEauthorblockA{\textsuperscript{1}Tsinghua University \qquad \textsuperscript{2}The Chinese University of Hong Kong\\
\textsuperscript{3}Beihang University \qquad \textsuperscript{4}The University of Hong Kong}}
\IEEEaftertitletext{\begin{minipage}{\textwidth}
\centering\includegraphics[width=\textwidth,trim=0 2bp 0 9bp,clip]{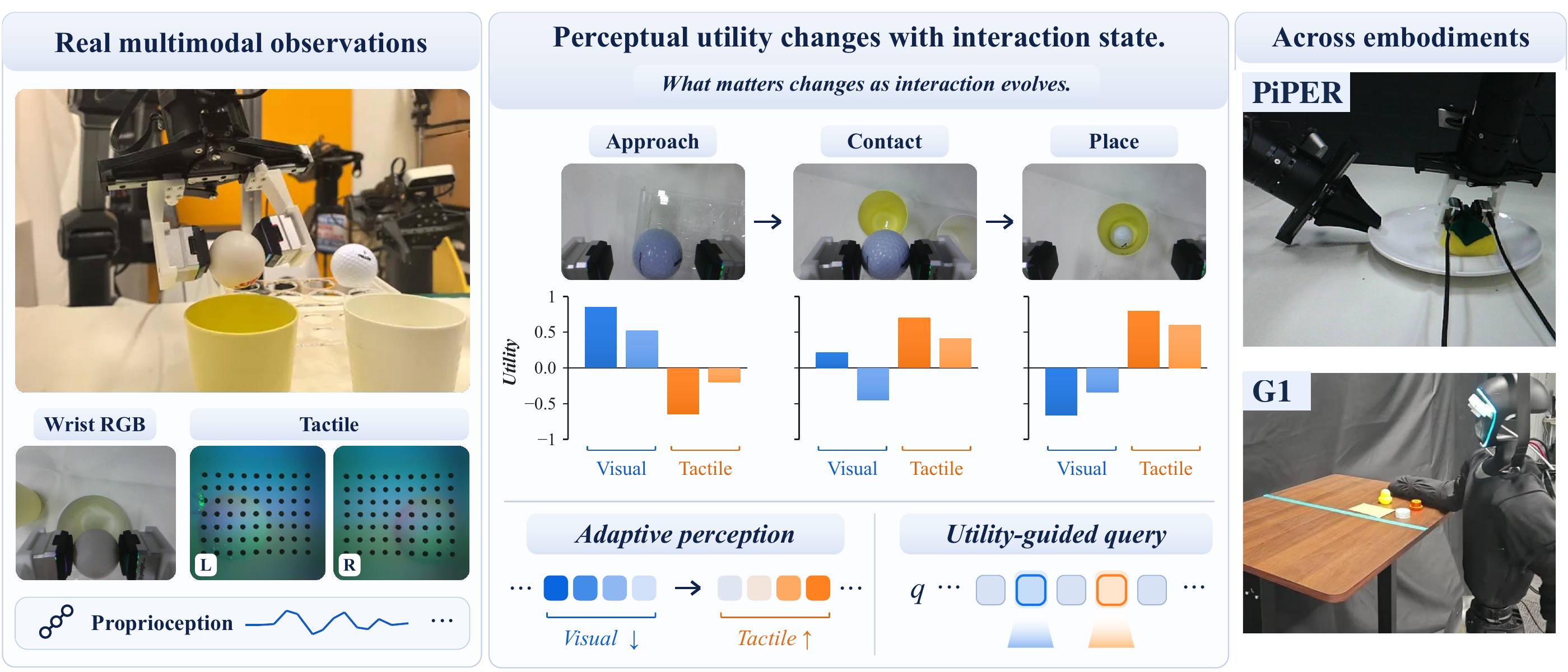}
\captionof{figure}{UViP addresses the changing relevance of vision and touch during contact-rich manipulation. It learns signed, action-aligned sensor utility from expert demonstrations to adapt sensory representations and attention as interaction evolves. Bars illustrate signed utilities across sensor groups. The right panel shows the robotic embodiments considered in our evaluation.}
\label{fig:overview}\smallskip
\end{minipage}}
\maketitle

\begin{abstract}
\setlength{\baselineskip}{9.47pt}%
\setlength{\spaceskip}{0.24em plus 0.11em minus 0.045em}%
Effective visuotactile manipulation requires robots to adaptively exploit vision and touch as contact conditions evolve. However, imitation learning supervises what action to take without explicitly supervising which sensory observations are informative for that action. We introduce UViP, a framework that extracts continuous, signed sensor utility from expert demonstrations without additional annotation. UViP measures how masking each sensor group changes a frozen teacher's loss on the demonstrated action. A student policy predicts these window-level utilities from its observation history and uses them to modulate sensory features and guide attention. On ManiFeel, aligning utility targets with their demonstration windows improves mean success by 7 percentage points over shuffling targets within tasks. Conditioning both feature modulation and attention on predicted utility outperforms conditioning attention alone on all nine tasks. UViP improves mean success across three simulation benchmarks spanning three policy architectures, with gains of 11.4 and 22.5 percentage points over Diffusion Policy on ManiFeel and real-world dual-arm tasks, respectively.
Videos and interactive visualizations are available at \textcolor[HTML]{184D82}{\url{https://ggkiller-air.github.io/UViP-Page/}}.
\end{abstract}
\IEEEpeerreviewmaketitle

\begin{figure*}[t]
    \centering
    \includegraphics[width=\textwidth,trim=0 11bp 0 11bp,clip]{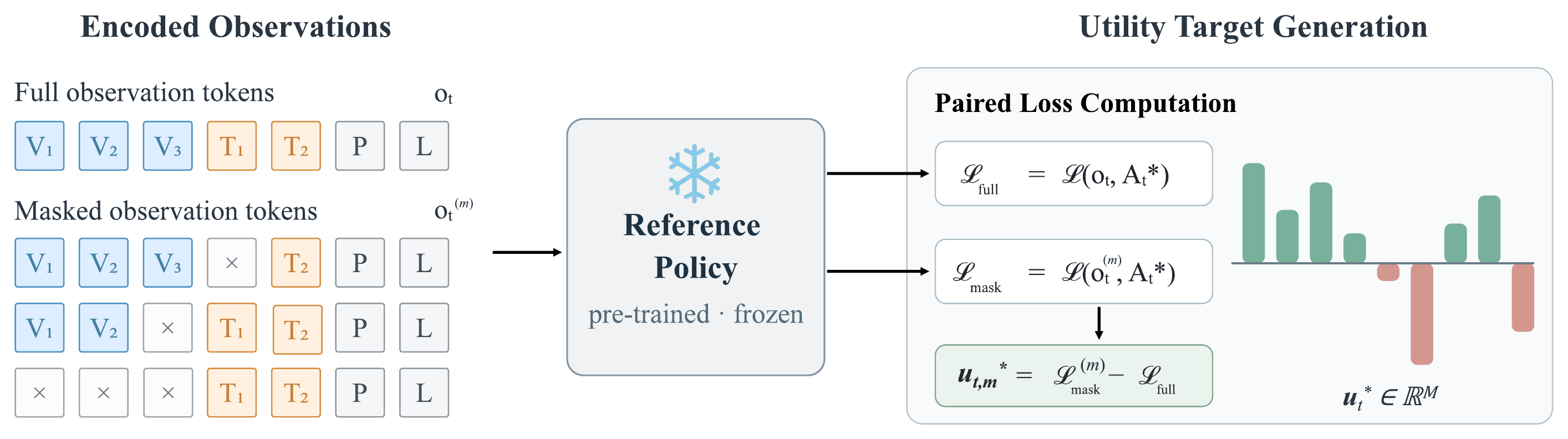}
    \caption{Action-aligned utility supervision without manual annotation. To quantify the contribution of each sensor group to expert action prediction, a frozen teacher evaluates the same expert action with full and selectively masked observations. The masked-minus-full loss defines signed sensor utility.}
\label{fig:utility_labeling}
\end{figure*}

\section{Introduction}
Vision and touch provide complementary information during contact-rich manipulation. A camera can guide a peg toward a hole. As the peg obscures the opening, fingertip sensors register the forces transmitted through it. Their relative utility can change within a single insertion attempt.

Learning when to rely on each sensor poses a supervision problem. An expert demonstration records visual and tactile observations together with corrective motion, but rarely specifies which observations help predict a particular action. While action supervision can encourage useful multisensory representations, it provides no explicit signal for how sensory contributions should adapt to individual interaction contexts.

Existing policies adapt fusion to a predicted task stage~\cite{feng2024msbot}, use force to guide attention~\cite{li2025adaptac}, or respond to tactile feedback between planned actions~\cite{xue2025rdp}. However, sensory utility can vary within the same task stage or under similar conditions. These approaches do not explicitly quantify how much each sensor contributes to predicting a demonstrated action.

Our key insight is that expert actions provide not only targets for imitation, but also a reference for estimating the context-dependent utility of sensory observations. We score the same expert action with a frozen teacher, masking one visual or tactile token group while holding all other inputs fixed (Fig.~\ref{fig:utility_labeling}). The loss difference quantifies how much that group helps or hinders the teacher's prediction. This signed loss difference provides a continuous, action-aligned utility label for each observation window without additional annotation.

At execution, the expert action is unavailable. UViP therefore trains a student to predict utility from its observation history (Fig.~\ref{fig:overview}). Predicted utilities modulate visual and tactile features and condition their attention query. Only the student runs on the robot. We hypothesize that a policy benefits from learning how the utility of each sensor varies across actions within a task.

On ManiFeel, we compare students with and without utility supervision and assess how each pathway affects success. We test action alignment separately by shuffling utility targets across windows within each task (Appendix~\ref{app:alignment}). We further evaluate UViP with Diffusion Policy and SimpleTouch on UniVTAC, and with VTLA on Tabero. Physical evaluations cover six tasks on AgileX and G1.

\noindent\textbf{Contributions.}
\begin{itemize}
\item We formulate continuous, signed sensor utility from the change in a teacher's loss on demonstrated actions, providing window-level supervision without manually labeling the relevance of individual sensors.
\item We introduce utility-conditioned feature modulation and attention, allowing a policy to adapt sensory representations and retrieval according to predicted utility.
\item Through controlled utility-alignment experiments and evaluations across policy architectures and robotic embodiments, we demonstrate the value of context-specific utility supervision for contact-rich manipulation.
\end{itemize}

\section{Related Work}

\subsection{Visuotactile Representation and Control}
Vision and touch provide complementary evidence about the outcome of a manipulation action. A camera can capture the pose of an object relative to the gripper, while fingertip observations reveal how the object sits between the fingers. This complementarity has been studied in regrasping~\cite{calandra2018more}, contact-rich control~\cite{lee2020}, and in-hand object rotation~\cite{qi2023}. Visuo-Tactile Transformers~\cite{chen2023vtt} learn interactions between visual and tactile tokens through attention, while 3D-ViTac~\cite{huang2024vitac} brings visual geometry and tactile measurements into a common 3D representation. ViTacFormer~\cite{vitacformer} couples cross-modal attention with autoregressive prediction of future tactile observations.

A policy must also accommodate differences in what tactile sensors measure and where they are placed. Sparsh~\cite{higuera2024sparsh} and transferable tactile transformers~\cite{zhao2024t3} study how tactile representations transfer across sensors and tasks. Other approaches use force-based pretraining for 3D tactile signals~\cite{canonical} or train a common policy across tactile sensors~\cite{yuan2026ftp}. Beyond fingertip sensing, TACTIC~\cite{tactic} uses contact along the arm for manipulation, TACT~\cite{murooka2025tact} incorporates tactile observations into action chunking for humanoid control, and Uni-VLaT~\cite{univlat} adapts vision-language-action policies to distributed whole-body touch. Benchmarks such as ManiFeel~\cite{luu2025manifeel}, UniVTAC~\cite{chen2026univtac}, and OpenViTac~\cite{openvitac} enable comparisons across tasks and sensing configurations. Within a fixed configuration, however, a sensor that is useful on average may provide little additional information for a particular action.

The timing of feedback also matters for control. Action Chunking with Transformers~\cite{zhao2023act} and Diffusion Policy~\cite{chi2023diffusion} predict sequences of actions from observations. Reactive Diffusion Policy~\cite{xue2025rdp} incorporates fast tactile feedback between updates of a slower policy. TouchGuide~\cite{touchguide} steers action generation at inference time, while ViTaR~\cite{vitar} learns visuotactile residual corrections to a pretrained policy. Contact-Grounded Policy~\cite{cgp} jointly predicts robot states and tactile feedback to generate contact-consistent control targets. Predicting what the robot will feel and estimating how much the current reading helps predict its next action are complementary objectives.

\subsection{Adaptive Multisensory Fusion}
One way to adapt fusion is to infer how far the robot has progressed through a task. MS-BOT~\cite{feng2024msbot} predicts the task stage and uses it to guide multisensory fusion. Li et al.~\cite{li2025adaptac} use force to guide attention over visual and tactile features and introduce an auxiliary objective that predicts future force. FACTR~\cite{factr} encourages policies to attend to force through a training curriculum. Tactile-WAM~\cite{wu2026tactilewam} allows action queries to access tactile tokens while restricting access from video queries.

Motion provides another cue for fusion. Flow Before Imitation~\cite{chen2026flow} models how tactile signals relate to object motion during in-hand manipulation. Xu et al.~\cite{xu2026seeing} use the correlation between transient and cumulative tactile motion to distinguish contact states.

Hypernetworks provide a way to adapt different parts of a policy. Hyper-GoalNet~\cite{hypergoal} generates policy parameters from goal specifications. HyperTASR~\cite{hypertasr} modulates scene representations according to task objectives and execution phase. Even within a single insertion phase, a visible offset may guide one correction, while an occluded contact may leave fingertip readings as the clearest evidence for the next. UViP conditions feature modulation~\cite{perez2018film} and attention on estimates of how much each sensor group contributes to predicting the current expert action chunk.

\subsection{Supervision from Demonstrations and Sensor Utility}
The information available in demonstrations determines which aspects of contact can be supervised. TactAlign~\cite{tactalign} aligns tactile observations for human-to-robot transfer, and Dex-X~\cite{dexx} recovers tactile feedback through simulated interaction from human videos. When contact forces are recorded, DexForce~\cite{dexforce} derives force-informed action targets from kinesthetic demonstrations, while Adaptive Compliance Policy~\cite{acp} learns how the robot should yield during contact. Other methods supervise perception directly. ViewPACT~\cite{viewpact} uses privileged pose information during training, and TACIT~\cite{tacit} uses measured contacts to supervise spatial attention. A contact location tells the policy where to look. Whether the corresponding observation improves prediction of the demonstrated action is a separate question.

Peng et al.~\cite{peng2022balanced} modulate gradients during training to balance learning across modalities. At the level of an individual prediction, removal-based attribution measures how the output changes when an input is withheld~\cite{covert2021removing}. Shapley-based methods average marginal contributions over different subsets of inputs~\cite{shap}, an approach used for sample-level modality valuation in multimodal classification~\cite{wei2024valuation}. In robot manipulation, IMPACT-VLA~\cite{kim2026impactvla} uses counterfactual rollouts to assess how perturbing a modality during a behavioral phase affects subsequent closed-loop behavior. UViP measures the signed change in a frozen teacher's loss on the same expert action chunk when one sensor group is masked and all others remain available. Two sensors that convey similar information can therefore each have low utility when the other is present.

Masking can also promote robustness to missing inputs~\cite{neverova2016moddrop} or support multimodal representation learning for manipulation~\cite{sferrazza}. In UViP, paired full and masked predictions provide offline supervision for a student. The expert action plays two roles here. It is the target for imitation and, through the teacher, a source of privileged information~\cite{privileged} about the usefulness of each observation.

\section{Method}\label{sec:method}
\begin{figure*}[t]
\centering
\includegraphics[width=\textwidth]{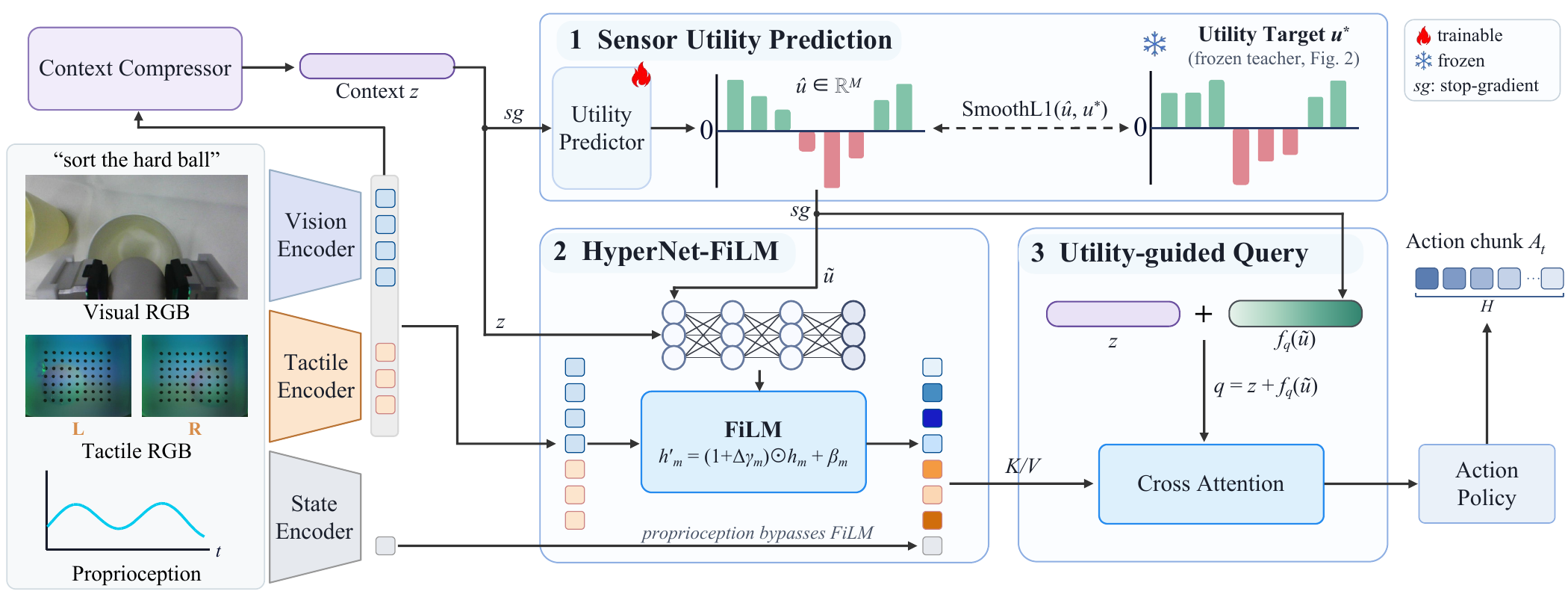}
\caption{UViP architecture for utility-conditioned adaptive perception. The student predicts context-dependent sensor utility from observation history. HyperNet-FiLM adapts what information each sensor representation provides, while utility-guided cross-attention adapts what information the policy retrieves to generate actions as interaction conditions evolve.}
\label{fig:policy}
\end{figure*}

UViP enables a visuotactile policy to adaptively determine which sensory observations are useful for action generation. It first derives action-aligned utility labels from expert demonstrations by evaluating the effect of masking individual sensor groups on a frozen teacher's prediction loss. A student policy then learns to predict these utilities from its observations and uses them to adapt sensory representations through HyperNet-FiLM~\cite{ha2017hypernetworks,perez2018film} and information retrieval through utility-conditioned attention. This allows the policy to adjust its reliance on vision and touch as interaction conditions evolve (Fig.~\ref{fig:policy}).

\subsection{Problem Formulation}
Each demonstration window pairs an observation history $o_t=(v_t,\tau_t,p_t)$ with an expert action chunk $A_t^*$, where $v_t$, $\tau_t$, and $p_t$ denote the visual, tactile, and proprioceptive observation histories, respectively. From $o_t$, the student estimates the contribution of each visual or tactile token group to the teacher's prediction of $A_t^*$, then uses those estimates to condition its own action generation.

\paragraph{Defining the utility target}
Let $G$ index a group of encoded observation tokens, and let $M_G(o_t)$ denote the teacher input with that group masked (Fig.~\ref{fig:utility_labeling}). We describe the formulation using the single-task ManiFeel setting for clarity. More generally, sensor groups follow the observation structure of each policy. In the single-task ManiFeel experiments, each task has a frozen teacher trained with 5\% image dropout. Masking sets either the camera or fingertip feature block to zero in both observation frames while preserving the other block and proprioception.

For teacher denoising loss $\ell_T$~\cite{ho2020denoising} and diffusion noise and timestep $\xi$, the utility of group $G$ is
\begin{equation}
 u_{t,G}=\mathbb{E}_{\xi}\big[\ell_T(M_G(o_t),A_t^*;\xi)-\ell_T(o_t,A_t^*;\xi)\big].
\end{equation}
Utility is continuous and signed: masking increases loss for positive utility and decreases it for negative utility. Because we mask each sensor group separately, vision and touch can both have high utility for the same action. For each ManiFeel window, we use 64 paired draws stratified by diffusion timestep. Each pair shares the same timestep and noise realization.

\subsection{Predicting sensor utility}
We normalize each sensor group's utility by its root mean square (RMS) over training windows:
\begin{equation}
 \bar u_{t,G}=\frac{u_{t,G}}{\sqrt{\mathbb{E}_{\mathrm{train}}[u_{t,G}^{2}]}}.
\end{equation}
If all targets for a group are zero, we set its divisor to one. Normalization preserves the sign and zero point of each target.

On single-task ManiFeel, visual, tactile, and proprioceptive histories produce three tokens $h_v,h_t,h_p$. A fusion network maps these tokens to a context vector $z$ from which a small predictor estimates both normalized utilities:
\begin{equation}
 \widehat u=g(\operatorname{sg}(z)),
\end{equation}
where $\operatorname{sg}$ stops gradients. Detaching the context prevents utility regression from updating the shared representation.

\subsection{Conditioning the policy}
Predicted utility modulates sensory features and conditions the query that retrieves them. Both pathways use $\tilde u=\operatorname{sg}(\widehat u)$ so the action loss cannot update the utility predictor.

\paragraph{Modulating sensor features}
The policy concatenates projections of context and utility into $r=[f_z(z);f_u(\tilde u)]$. A separate head for each sensor $m\in\{v,t\}$ produces a channel-wise scale update and bias:
\begin{equation}
\begin{aligned}
 (\Delta\gamma_m,\beta_m) &= H_m(r),\\
 h'_m &= (1+\Delta\gamma_m)\odot h_m+\beta_m.
\end{aligned}
\end{equation}
FiLM starts as an identity map to preserve the initial sensory features. Proprioception bypasses this modulation.

\paragraph{Querying the observations}
Utility also shifts the query that reads the three tokens $H'=(h'_v,h'_t,h_p)$:
\begin{equation}
\begin{aligned}
 q &= z+f_q(\tilde u),\\
 c &= \mathrm{MHA}(q,H',H').
\end{aligned}
\end{equation}
The query pathway is initialized to use context alone. Four-head attention~\cite{vaswani2017attention} produces $c$, which passes through normalization and a residual feed-forward block to condition the action U-Net for action chunk prediction.

\subsection{Training and policy integration}
For each ManiFeel task, we initialize the visual and tactile ResNet encoders~\cite{he2016deep} with the teacher's exponential moving average (EMA) weights. We train the fusion layers and action U-Net from scratch. With utility supervision, we train only the utility predictor in the first epoch, then minimize
\begin{equation}
 \mathcal{L}_{\mathrm{student}}=\mathcal{L}_{\mathrm{action}}+\lambda_u\mathcal{L}_{\mathrm{utility}},\qquad \lambda_u=0.05,
\end{equation}
where $\mathcal{L}_{\mathrm{action}}$ is the denoising loss and $\mathcal{L}_{\mathrm{utility}}$ is the Smooth L1 loss between $\widehat u$ and the normalized targets $\bar u_t$. Students without utility supervision minimize only $\mathcal{L}_{\mathrm{action}}$. At execution, the student predicts action chunks from two observation frames using receding-horizon control.

On UniVTAC, we integrate UViP with Diffusion Policy and SimpleTouch. Individual camera views and left and right tactile readings form distinct sensor groups. On Tabero, we apply group masking to the language-conditioned VTLA policy, whose actions include grip-force targets. Baseline and adapted VTLA use the same hybrid controller.

On AgileX PiPER, we integrate UViP with Diffusion Policy. A utility-conditioned query attends to proprioception and modulated features from three RGB cameras and two GelSight Mini sensors.

On the Unitree G1, we use the Isaac-GR00T backbone and observation setup of Uni-VLaT~\cite{univlat}. The baseline (\textit{Original} in Table~\ref{tab:hardware}b) is fine-tuned with the action loss alone. Both policies receive egocentric stereo RGB images, a language instruction, and proprioception. With touch enabled, both also receive four frames of tactile readings from eight upper-body regions.

\section{Experiments}
\begingroup
\let\subsection\experimentheading

Our experiments address three questions.
\researchq{1} How does utility supervision affect manipulation success across policy architectures?
\researchq{2} How does UViP affect modality fusion and grip force during manipulation?
\researchq{3} Do the gains extend to real-world manipulation on different robots?

\subsection*{Experimental Setup}
For a fair comparison with single-task baselines on ManiFeel~\cite{luu2025manifeel}, we train a separate Diffusion Policy (DP)~\cite{chi2023diffusion} for each of nine tasks, with and without UViP. On UniVTAC~\cite{chen2026univtac}, we evaluate DP and SimpleTouch~\cite{yang2026simpletouch} on the same five tasks. We evaluate UViP on both benchmarks with 100 trials per task. On Tabero~\cite{wu2026tabero}, we evaluate language-conditioned VTLA on nine objects under two grasp instructions, \textit{Gentle} and \textit{Firm}, with 50 trials per object and instruction in the public minicase configuration~\cite{taberocode}. We run closed-loop simulations on RTX~3090 GPUs and average success rates equally across tasks.

\begin{table}[!t]
\centering\caption{Single-task success rates on ManiFeel (\%).}
\label{tab:main}\papertablestyle\renewcommand{\arraystretch}{1.10}
\begin{tabular*}{\columnwidth}{@{}l@{\extracolsep{\fill}}ccccc@{}}\toprule
Task & Tactile-WAM & $\pi_{0.5}$ & MS-BOT & DP & UViP\\\midrule
Peg insertion & 16 & 10 & 20 & 21 & \textbf{27}\\
USB insertion & 2 & 10 & 36 & 49 & \textbf{73}\\
Power plug insertion & 18 & 28 & 26 & 51 & \textbf{61}\\
Gear assembly & 38 & 22 & 56 & 57 & \textbf{63}\\
Nut--bolt assembly & 40 & 30 & 46 & 78 & \textbf{91}\\
Bulb installation & 68 & 36 & 58 & 72 & \textbf{74}\\
Peg reorientation & 34 & 42 & 40 & 39 & \textbf{45}\\
Object search & 4 & 56 & \textbf{84} & 69 & 83\\
Ball sorting & 74 & \textbf{96} & 84 & 72 & 94\\
\midrule Mean & 32.67 & 36.67 & 50.00 & 56.44 & \textbf{67.89}\\\bottomrule
\end{tabular*}
\end{table}

\begin{table}[!t]
\centering\caption{Success rates on UniVTAC (\%).}
\label{tab:uni}\papertablestyle\renewcommand{\arraystretch}{1.10}
\begin{tabular*}{\columnwidth}{@{}l@{\extracolsep{\fill}}cccc@{}}\toprule
& \multicolumn{2}{c}{DP} & \multicolumn{2}{c}{SimpleTouch}\\
\cmidrule(lr){2-3}\cmidrule(lr){4-5}
Task & Base & UViP & Base & UViP\\\midrule
Hole insertion & 8 & \textbf{16} & 79 & \textbf{84}\\
Tube insertion & 57 & \textbf{94} & 97 & \textbf{100}\\
Bottle lift & \textbf{42} & 41 & 100 & 100\\
Key extraction & 69 & \textbf{71} & 59 & \textbf{63}\\
Bottle placement & \textbf{19} & 16 & 43 & \textbf{48}\\\midrule
Mean & 39.0 & \textbf{47.6} & 75.6 & \textbf{79.0}\\\bottomrule
\end{tabular*}
\end{table}

\begin{table}[!t]
\centering\caption{Success and mean grip force on Tabero.}
\label{tab:tabero}\papertablestyle\renewcommand{\arraystretch}{1.10}
\begin{tabular*}{\columnwidth}{@{}l@{\extracolsep{\fill}}cccc@{}}\toprule
&\multicolumn{2}{c}{Gentle}&\multicolumn{2}{c}{Firm}\\
\cmidrule(lr){2-3}\cmidrule(lr){4-5}
Method & Success (\%) & Force (N) & Success (\%) & Force (N)\\\midrule
MS-BOT & 39 & 2.19 & 18 & 5.76 \\
Field+FS & 35.8 & 4.49 & 91.1 & 20.76\\\midrule
Field+FS + UViP & \textbf{75.1} & 8.29 & \textbf{92.4} & 23.73\\\bottomrule
\end{tabular*}
\end{table}

On hardware, we evaluate four tasks on AgileX PiPER dual arms and two on the G1 humanoid. Each policy uses 50 demonstrations and 20 evaluation trials per task.

\newpage
\subsection{Manipulation Performance in Simulation}
UViP outperforms DP on all nine ManiFeel tasks and ranks first on seven (Table~\ref{tab:main}). Mean success rises by 11.4 percentage points, from 56.44\% to 67.89\%. For DP, we use the Vision + TacRGB scores of Luu et al.~\cite{luu2025manifeel}, averaged over three seeds and the last ten epochs. We include MS-BOT~\cite{feng2024msbot} and the results of Wu et al.~\cite{wu2026tactilewam} for Tactile-WAM and $\pi_{0.5}$~\cite{black2025pi05} (50 trials per task).

In ball sorting, vision guides the gripper toward each ball. On contact, the dimples identify the golf ball the robot must lift. Tactile utility rises at each grasp (Fig.~\ref{fig:profiles}). UViP raises success from 72\% to 94\% on this task and from 78\% to 91\% in nut--bolt assembly, where the gripper repeatedly adjusts the nut against the bolt.

On UniVTAC, UViP raises mean success by 8.6 points for DP and 3.4 for SimpleTouch (Table~\ref{tab:uni}). Tube insertion explains much of this gap. DP improves from 57\% to 94\%, while SimpleTouch starts at 97\%. SimpleTouch gains five points each on hole insertion and bottle placement.

\begin{table}[!t]
\centering\caption{Effect of utility and FiLM on ManiFeel success (\%).}
\label{tab:ablation}\papertablestyle\renewcommand{\arraystretch}{1.16}
\begin{tabular*}{\columnwidth}{@{}l@{\extracolsep{\fill}}cccc@{}}\toprule
& \multicolumn{2}{c}{Without utility} & \multicolumn{2}{c}{With utility}\\
\cmidrule(lr){2-3}\cmidrule(lr){4-5}
Task & No FiLM & FiLM & Query only & Query + FiLM\\\midrule
Peg insertion & 20 & 19 & 24 & 27\\
USB insertion & 60 & 64 & 68 & 73\\
Power plug insertion & 53 & 56 & 57 & 61\\
Gear assembly & 55 & 50 & 59 & 63\\
Nut--bolt assembly & 84 & 87 & 86 & 91\\
Bulb installation & 70 & 74 & 67 & 74\\
Peg reorientation & 39 & 37 & 42 & 45\\
Object search & 78 & 81 & 77 & 83\\
Ball sorting & 80 & 80 & 84 & 94\\\midrule
Mean & 59.89 & 60.89 & 62.67 & \textbf{67.89}\\\bottomrule
\end{tabular*}
\end{table}

\newpage
On Tabero, the same object calls for different grip forces depending on the instruction. Relative to the published Field+FS results~\cite{taberocode}, UViP raises VTLA's success rate from 35.8\% to 75.1\% under Gentle and from 91.1\% to 92.4\% under Firm (Table~\ref{tab:tabero}). For each instruction, we select one UViP checkpoint and average grip force over successful trials within each task. Under Gentle, the increase in success coincides with a change in how firmly the gripper holds the object. Mean grip force rises from 4.49 to 8.29\,N under this instruction and remains well below the 23.73\,N applied under Firm.

\subhead{Utility conditioning.} The attention query controls how much weight each sensor receives, while FiLM scales and shifts the visual and tactile features before the query reads them. To test how each pathway benefits from predicted utility, we train four variants of the same student on each ManiFeel task (Table~\ref{tab:ablation}).

The two variants without utility supervision omit both the utility loss and the predicted utility input. Their query depends on the observation context alone, as does FiLM when enabled. The two variants with utility supervision use the prediction to condition either the query alone or both the query and FiLM.

Without utility supervision, adding FiLM driven by observation context alone improves mean success by one percentage point, from 59.89\% to 60.89\%. When the query already uses utility, adding utility-conditioned FiLM improves success on all nine tasks. Mean success rises from 62.67\% to 67.89\%, a gain of 5.22 points.

Adding FiLM to the utility-conditioned query helps most in ball sorting. Without utility, the student succeeds in 80\% of trials with or without FiLM. With utility in the query alone, success reaches 84\%. Giving FiLM the same utility prediction raises success to 94\%. In this task, using utility to adapt visual and tactile features adds ten points beyond using it to distribute attention across sensors.

\clearpage
\twocolumn[{\begin{minipage}{\textwidth}
\centering\includegraphics[width=\textwidth]{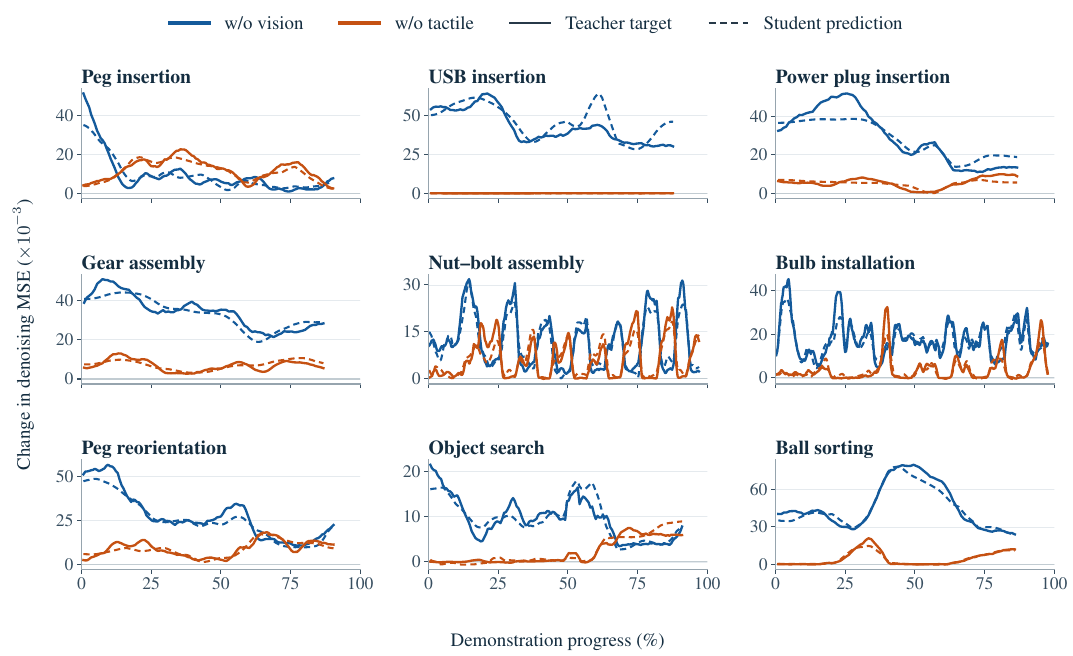}
\captionof{figure}{The student tracks when vision and touch help predict actions. Solid curves show the teacher's denoising MSE with vision (blue) or touch (orange) masked, minus its MSE with full input. Dashed curves show the student's predictions from full observations. Each panel shows smoothed curves for one ManiFeel demonstration on its own vertical scale.}
\label{fig:profiles}
\end{minipage}\vspace{6pt}}]

\subsection{Modality Fusion and Contact Behavior}
The solid curves in Fig.~\ref{fig:profiles} show how much each sensor helps the teacher predict the demonstrated action. In ball sorting, masking touch raises the teacher's error as the fingers close around each ball. The increase is larger at the first grasp. Between grasps, as the open gripper moves toward the next ball, tactile utility falls nearly to zero and visual utility peaks.

Masking vision also raises the teacher's error during both grasps. Because the teacher masks one modality at a time (Eq.~(1)), the positive tactile utility measures what contact adds even when vision and proprioception remain available.

Even similar insertion tasks differ in when each sensor helps. In peg insertion, visual utility peaks at the outset and then falls as tactile utility rises. Masking touch incurs the larger penalty through much of the insertion. In power plug insertion, masking vision has the larger effect throughout the motion, even as tactile utility rises near the end.

USB insertion illustrates the distinction between contact and utility. In this ManiFeel demonstration, the tactile RGB images change little as the gripper advances. The rectangular imprint shifts slightly near the end. Masking touch barely changes the teacher's error even with the plug in the gripper, so tactile utility stays close to zero.

\newpage
The student predicts utility from observations alone (dashed curves in Fig.~\ref{fig:profiles}). In ball sorting, it captures the stronger tactile response at the first grasp, the peak in visual utility between grasps, and the second rise in tactile utility. In nut--bolt assembly, it tracks repeated shifts between the two modalities.

We compute Pearson correlations between predictions and targets before smoothing. Across the nine demonstrations, one per task, the median correlation is 0.92 for vision and 0.88 for touch.

\subhead{Attention and feature modulation.} As the fingers close around a ball, both the contact imprint and predicted utility change. To isolate the effect of utility, we run the student twice on the same observation. We first use the current prediction in both the query and FiLM. We then replace it in one pathway with its mean over the demonstration, keeping the other pathway unchanged.

We measure shifts in attention over vision, touch, and proprioception by the total variation distance between the two distributions. In all nine demonstrations, fixing utility in the query shifts more attention than fixing it in FiLM. The shifts average 2.15\% for the query and 0.23\% for FiLM. Ball sorting shows the largest query effect at 4.71\%.

\clearpage
\twocolumn[{\begin{minipage}{\textwidth}
\centering\includegraphics[width=\textwidth]{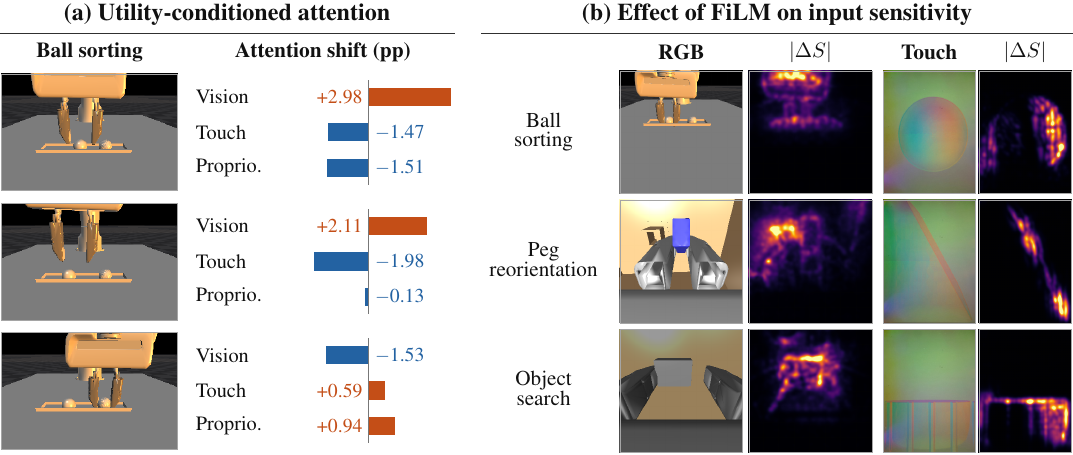}
\captionof{figure}{Utility shifts attention across sensors and changes sensitivity within each image. We compare current utility against its demonstration mean in one pathway at a time. (a) Bars show attention shifts in ball sorting (current minus mean, in percentage points) when conditioning the query. (b) Brighter pixels show larger absolute changes in the fused representation's sensitivity $|\Delta S|$ when conditioning FiLM. Each map is scaled independently.}
\label{fig:fusion}
\end{minipage}\vspace{6pt}}]

Figure~\ref{fig:fusion}a shows how the direction of this shift changes over the course of ball sorting. With the gripper open before and between grasps, the current utility increases attention to vision by 2.98 and 2.11 percentage points relative to the demonstration mean. With the textured ball between the fingers, the same comparison yields a 1.53-point decrease for vision and increases of 0.59 and 0.94 points for touch and proprioception. In these examples, the query directs more attention to vision during the approach and to touch and proprioception as the fingers close.

FiLM changes the keys and values in Eq.~(5), so it can alter the information retrieved even when the attention weights change little. In ball sorting, replacing the current utility in FiLM with its mean shifts attention by only 0.56\% but changes the tactile token by 8.89\% in relative norm. In peg insertion, the same intervention shifts attention by 0.38\% and changes the vector that conditions action prediction by 2.75\% in relative norm.

In Fig.~\ref{fig:fusion}b, changes in pixel sensitivity follow the ball's circular imprint, the diagonal edge in peg reorientation, and the striped imprint in object search. Across the sampled windows, the largest centroid shifts are 0.56 pixels for vision and 1.01 pixels for touch. FiLM mainly adjusts response strength within regions the policy already uses (Appendices~\ref{app:maps} and~\ref{app:contact}).

\subhead{Grip force.} On Tabero, VTLA predicts grip force as part of the action. To measure how UViP changes grip force under each instruction, we rerun Field+FS and UViP from the same 90 initial states. We fix each policy's weights across instructions, match policy noise and language templates across policies, and average force over entire episodes, including failures.

\newpage
\begin{figure}[!t]
\centering\includegraphics[width=\columnwidth]{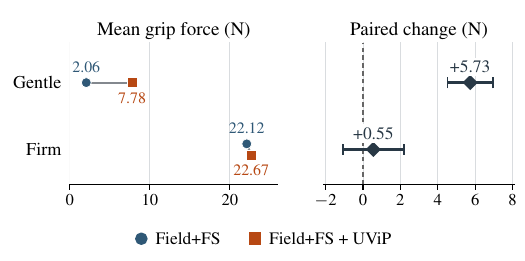}
\caption{UViP increases grip force mainly under Gentle on Tabero. The left panel shows mean grip force across 90 matched starts per instruction, including failures. The right panel shows paired differences from Field+FS with 95\% bootstrap confidence intervals.}
\label{fig:force}
\end{figure}

\noindent Relative to Field+FS, UViP increases mean grip force by 5.73\,N under Gentle and 0.55\,N under Firm (Fig.~\ref{fig:force}). The increase is 5.17\,N larger under Gentle (95\% paired bootstrap interval, 3.02 to 7.30\,N). Under Gentle, the gap in mean force grows from near zero in the first third of the episode to 9.81\,N in the final third (Appendix~\ref{app:force}). UViP retains a clear distinction between the two instructions, applying 7.78\,N under Gentle and 22.67\,N under Firm.

The firmer grasp under Gentle emerges without any additional reward or constraint on grip force. Both policies learn to predict grip force from demonstrations and use the same controller. UViP adds supervision on how much each sensor helps predict the demonstrated action.

We observed a similar pattern on hardware. In the dual-arm trials described below, grasps appeared firmer with UViP, and the robot succeeded more often on all four tasks.

\clearpage
\twocolumn[{\begin{minipage}{\textwidth}
\centering\includegraphics[width=\textwidth]{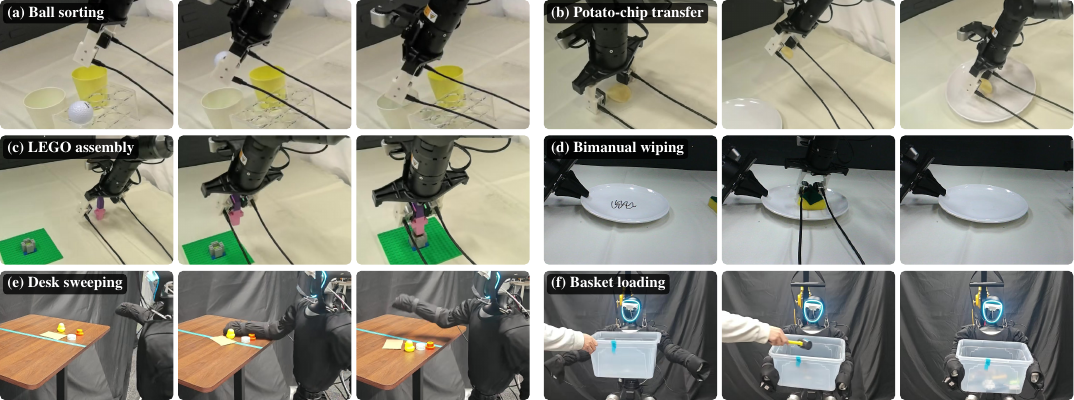}
\captionof{figure}{Six tasks test UViP across robots and contact conditions. (a--d) AgileX PiPER dual arms sort balls, transfer a potato chip, assemble LEGO bricks, and wipe a plate. (e--f) The G1 humanoid sweeps objects across a line and supports a basket as a person loads it.}
\label{fig:hardware}
\end{minipage}\vspace{6pt}}]
\begin{table}[t]
\centering\caption{Real-world success rates (\%) over 20 trials per task.}
\label{tab:hardware}\papertablestyle\renewcommand{\arraystretch}{1.10}
\textit{(a) AgileX PiPER dual arms}\par
\begin{tabular*}{\columnwidth}{@{}l@{\extracolsep{\fill}}ccc@{}}\toprule
Task & DP & RDP & UViP\\\midrule
Ball sorting & 55 & 50 & \textbf{65}\\
Potato-chip transfer & 35 & 50 & \textbf{75}\\
LEGO assembly & 15 & 25 & \textbf{30}\\
Bimanual wiping & 70 & 50 & \textbf{95}\\\midrule Mean & 43.75 & 43.75 & \textbf{66.25}\\\bottomrule
\end{tabular*}
\par\smallskip\textit{(b) G1 humanoid}\par
\begin{tabular*}{\columnwidth}{@{}l@{\extracolsep{\fill}}cccc@{}}\toprule
& \multicolumn{2}{c}{Without touch} & \multicolumn{2}{c}{With touch}\\
\cmidrule(lr){2-3}\cmidrule(lr){4-5}
Task & Original & UViP & Original & UViP\\\midrule
Desk sweeping & 40 & \textbf{70} & 55 & \textbf{65}\\
Basket loading & 35 & \textbf{60} & 60 & \textbf{80}\\\midrule Mean & 37.5 & \textbf{65.0} & 57.5 & \textbf{72.5}\\\bottomrule
\end{tabular*}
\end{table}

\subsection{Real-World Manipulation}
We evaluate six tasks on two robots (Fig.~\ref{fig:hardware}). Appendix~\ref{app:hardware} gives the full success criteria.

\subhead{Dual-arm manipulation.} The AgileX PiPER arms use GelSight Mini sensors~\cite{yuan2017gelsight}. For ball sorting, each ball must land in its assigned cup. For chip transfer, the chip must reach the plate intact. The LEGO bricks must snap together during assembly. In bimanual wiping, one arm must steady the plate while the other removes the marks.

UViP achieves 66.25\% mean success, 22.5 percentage points above both DP and Reactive Diffusion Policy (RDP)~\cite{xue2025rdp} (Table~\ref{tab:hardware}a). Chip transfer and wiping account for 13 of the 18 additional successes over DP. UViP succeeds in 15 of 20 transfers and 19 of 20 wiping trials, compared with 7 and 14 for DP. Window-level utility lets the policy adjust its reliance on touch both as the fingers close on the chip and throughout each wiping stroke.

\newpage
\subhead{Humanoid manipulation.} In desk sweeping, G1 must move all objects across a marked line without dropping any. In basket loading, it must hold the basket as a person adds objects and then let the person take it back.

We compare UViP with the original policy under the same sensor settings (Table~\ref{tab:hardware}b). UViP raises mean success from 57.5\% to 72.5\% with touch and from 37.5\% to 65.0\% without it. The latter gain shows that the policy also benefits from estimating the utility of its remaining observations.

Comparing the two UViP variants, touch helps most in basket loading, where success rises from 12 to 16 of 20 trials. G1 can see objects cross the line during sweeping. During loading, the basket can stay at the same height as its weight changes. Touch helps G1 adjust its support to the added load.

\endgroup

\section{Conclusion}
We introduced UViP, a framework for learning when to rely on vision and touch from expert demonstrations. For each demonstration window, UViP measures how masking each sensor changes a teacher's error in predicting the expert action. The student learns to predict these utilities from its observations and uses them to modulate sensory features and guide attention.

UViP improved mean success across three simulation benchmarks and two robot platforms. On all nine ManiFeel tasks, conditioning both pathways on predicted utility outperformed conditioning attention alone. Compared with Diffusion Policy, UViP raised mean success by 11.4 percentage points on ManiFeel and 22.5 points on four real-world dual-arm tasks. These results show that the same expert actions that teach a robot what to do can also teach it which sensory cues to use as contact evolves.

\clearpage
\raggedbottom
\let\savedbibitem\bibitem
\newcount\refcount
\def\bibitem{\global\advance\refcount by 1\relax\ifnum\refcount=49\relax\newpage\fi\savedbibitem}
\bibliographystyle{plainnat}
\bibliography{references}

@article{luu2025manifeel,
  title={{ManiFeel: Benchmarking and understanding visuotactile manipulation policy learning}},
  author={Luu, Quan Khanh and Zhou, Pokuang and Xu, Zhengtong and Zhang, Zhiyuan and Qiu, Qiang and She, Yu},
  journal={arXiv preprint arXiv:2505.18472},
  year={2025}
}

@InProceedings{feng2024msbot,
  title = {{Play to the Score: Stage-Guided Dynamic Multi-Sensory Fusion for Robotic Manipulation}},
  author = {Feng, Ruoxuan and Hu, Di and Ma, Wenke and Li, Xuelong},
  booktitle = {Proceedings of The 8th Conference on Robot Learning},
  pages = {340--363},
  year = {2025},
  volume = {270},
}

@InProceedings{huang2024vitac,
  title = 	 {{3D-ViTac: Learning Fine-Grained Manipulation with Visuo-Tactile Sensing}},
  author =       {Huang, Binghao and Wang, Yixuan and Yang, Xinyi and Luo, Yiyue and Li, Yunzhu},
  booktitle = 	 {Proceedings of The 8th Conference on Robot Learning},
  pages = 	 {2557--2578},
  year = 	 {2025},
  volume = 	 {270},
}

@INPROCEEDINGS{xue2025rdp, 
    AUTHOR    = {Han Xue AND Jieji Ren AND Wendi Chen AND Gu Zhang AND Fang Yuan AND Guoying Gu AND Huazhe Xu AND Cewu Lu}, 
    TITLE     = {{Reactive Diffusion Policy: Slow-Fast Visual-Tactile Policy Learning for Contact-Rich Manipulation}}, 
    BOOKTITLE = {Proceedings of Robotics: Science and Systems}, 
    YEAR      = {2025}, 
    ADDRESS   = {LosAngeles, CA, USA}, 
    MONTH     = {June}, 
    DOI       = {10.15607/RSS.2025.XXI.052} 
}

@inproceedings{li2025adaptac,
  title={{Adaptive visuo-tactile fusion with predictive force attention for dexterous manipulation}},
  author={Li, Jinzhou and Wu, Tianhao and Zhang, Jiyao and Chen, Zeyuan and Jin, Haotian and Wu, Mingdong and Shen, Yujun and Yang, Yaodong and Dong, Hao},
  booktitle={2025 IEEE/RSJ International Conference on Intelligent Robots and Systems (IROS)},
  pages={3232--3239},
  year={2025},
  organization={IEEE}
}

@inproceedings{wei2024valuation,
  title={{Enhancing multimodal cooperation via sample-level modality valuation}},
  author={Wei, Yake and Feng, Ruoxuan and Wang, Zihe and Hu, Di},
  booktitle={2024 IEEE/CVF Conference on Computer Vision and Pattern Recognition (CVPR)},
  pages={27328--27337},
  year={2024},
  organization={IEEE}
}

@article{chen2026univtac,
  title={{UniVTAC: A unified simulation platform for visuo-tactile manipulation data generation, learning, and benchmarking}},
  author={Chen, Baijun and Wan, Weijie and Chen, Tianxing and Guo, Xianda and Xu, Congsheng and Qi, Yuanyang and Zhang, Haojie and Wu, Longyan and Xu, Tianling and Li, Zixuan and others},
  journal={arXiv preprint arXiv:2602.10093},
  year={2026}
}

@INPROCEEDINGS{chi2023diffusion, 
    AUTHOR    = {Cheng Chi AND Siyuan Feng AND Yilun Du AND Zhenjia Xu AND Eric Cousineau AND Benjamin CM Burchfiel AND Shuran Song}, 
    TITLE     = {{Diffusion Policy: Visuomotor Policy Learning via Action Diffusion}}, 
    BOOKTITLE = {Proceedings of Robotics: Science and Systems}, 
    YEAR      = {2023}, 
    ADDRESS   = {Daegu, Republic of Korea}, 
    MONTH     = {July}, 
    DOI       = {10.15607/RSS.2023.XIX.026} 
}

@inproceedings{perez2018film,
  title={{FiLM: Visual reasoning with a general conditioning layer}},
  author={Perez, Ethan and Strub, Florian and De Vries, Harm and Dumoulin, Vincent and Courville, Aaron},
  booktitle={Proceedings of the AAAI conference on artificial intelligence},
  volume={32},
  year={2018}
}

@InProceedings{wu2026tabero,
  title = 	 {{Tabero: Learning Gentle Manipulation with Closed-Loop Force Feedback from Vision, Touch, and Language}},
  author =       {Wu, Qiwei and Zhang, Rui and Xiang, Xin and Li, Tao and Zhang, Weihua and Lai, Junjie and Xu, Renjing},
  booktitle = 	 {Proceedings of the 43rd International Conference on Machine Learning},
  pages = 	 {137579--137593},
  year = 	 {2026},
  volume = 	 {306},
}

@article{yuan2026ftp,
  title={{FTP-1: A generalist foundation tactile policy across tactile sensors for contact-rich manipulation}},
  author={Yuan, Chengbo and Zhang, Zicheng and Zhou, Mingjie and Chen, Wendi and Wang, Yi and Liu, Zhuoyang and Niu, Dantong and Wang, Shuo and Zhang, Hui and Zhang, Wenkang and others},
  journal={arXiv preprint arXiv:2606.13102},
  year={2026}
}

@article{yang2026simpletouch,
  title={{SimpleTouch: Can Vision-Language-Action Models Master Contact-Rich Manipulation Without Tactile Policy Pretraining?}},
  author={Yang, Chen and Shi, Linzhe and Wu, Changjie and Zhang, Hang and Chen, Ronghan and Zhang, Lingjun and Hu, Xu and Xu, Mu and Fan, Jiansheng and Wang, Chen},
  journal={arXiv preprint arXiv:2610.02784},
  year={2026}
}

@article{calandra2018more,
  title={{More than a feeling: Learning to grasp and regrasp using vision and touch}},
  author={Calandra, Roberto and Owens, Andrew and Jayaraman, Dinesh and Lin, Justin and Yuan, Wenzhen and Malik, Jitendra and Adelson, Edward H and Levine, Sergey},
  journal={IEEE Robotics and Automation Letters},
  volume={3},
  number={4},
  pages={3300--3307},
  year={2018},
  publisher={IEEE}
}

@InProceedings{chen2023vtt,
  title = 	 {{Visuo-Tactile Transformers for Manipulation}},
  author =       {Chen, Yizhou and Merwe, Mark Van der and Sipos, Andrea and Fazeli, Nima},
  booktitle = 	 {Proceedings of The 6th Conference on Robot Learning},
  pages = 	 {2026--2040},
  year = 	 {2023},
  volume = 	 {205},
}

@InProceedings{higuera2024sparsh,
  title = 	 {{Sparsh: Self-supervised touch representations for vision-based tactile sensing}},
  author =       {Higuera, Carolina and Sharma, Akash and Bodduluri, Chaithanya Krishna and Fan, Taosha and Lancaster, Patrick and Kalakrishnan, Mrinal and Kaess, Michael and Boots, Byron and Lambeta, Mike and Wu, Tingfan and Mukadam, Mustafa},
  booktitle = 	 {Proceedings of The 8th Conference on Robot Learning},
  pages = 	 {885--915},
  year = 	 {2025},
  volume = 	 {270},
}

@InProceedings{zhao2024t3,
  title = 	 {{Transferable Tactile Transformers for Representation Learning Across Diverse Sensors and Tasks}},
  author =       {Zhao, Jialiang and Ma, Yuxiang and Wang, Lirui and Adelson, Edward},
  booktitle = 	 {Proceedings of The 8th Conference on Robot Learning},
  pages = 	 {3766--3779},
  year = 	 {2025},
  volume = 	 {270},
}

@ARTICLE{neverova2016moddrop,
  author={Neverova, Natalia and Wolf, Christian and Taylor, Graham and Nebout, Florian},
  journal={IEEE Transactions on Pattern Analysis and Machine Intelligence}, 
  title={{ModDrop: Adaptive Multi-Modal Gesture Recognition}}, 
  year={2016},
  volume={38},
  number={8},
  pages={1692-1706},
  doi={10.1109/TPAMI.2015.2461544}}

@article{wu2026tactilewam,
  title={{Tactile-WAM: touch-aware world action model with tactile asymmetric attention}},
  author={Wu, Siyu and You, Linjing and Zhu, Junjie and Liu, Yaozu and Kaixiang, Huang and Yonghang, Chen and Li, Jituo and Zhang, Changhao and Liu, Jian and Chu, Hengshuo and others},
  journal={arXiv preprint arXiv:2606.26663},
  year={2026}
}

@INPROCEEDINGS{zhao2023act, 
    AUTHOR    = {Tony Z. Zhao AND Vikash Kumar AND Sergey Levine AND Chelsea Finn}, 
    TITLE     = {{Learning Fine-Grained Bimanual Manipulation with Low-Cost Hardware}}, 
    BOOKTITLE = {Proceedings of Robotics: Science and Systems}, 
    YEAR      = {2023}, 
    DOI       = {10.15607/RSS.2023.XIX.016} 
}

@misc{taberocode,
  author={{Tabero project maintainers}},
  title={{Tabero}: Local Minicase Rerun ({Isaac Lab} 2.3 + {Isaac Sim} 5.1)},
  howpublished={Official GitHub repository, Experiment Results},
  year={2026},
  note={Repository: NathanWu7/Tabero; Field+FS, minicase\_k09}
}

@InProceedings{black2025pi05,
  title = 	 {$\pi_{0.5}$: a Vision-Language-Action Model with Open-World Generalization},
  author =       {Black, Kevin and Brown, Noah and Darpinian, James and Dhabalia, Karan and Driess, Danny and Esmail, Adnan and Equi, Michael Robert and Finn, Chelsea and Fusai, Niccolo and Galliker, Manuel Y. and Ghosh, Dibya and Groom, Lachy and Hausman, Karol and ichter, brian and Jakubczak, Szymon and Jones, Tim and Ke, Liyiming and LeBlanc, Devin and Levine, Sergey and Li-Bell, Adrian and Mothukuri, Mohith and Nair, Suraj and Pertsch, Karl and Ren, Allen Z. and Shi, Lucy Xiaoyang and Smith, Laura and Springenberg, Jost Tobias and Stachowicz, Kyle and Tanner, James and Vuong, Quan and Walke, Homer and Walling, Anna and Wang, Haohuan and Yu, Lili and Zhilinsky, Ury},
  booktitle = 	 {Proceedings of The 9th Conference on Robot Learning},
  pages = 	 {17--40},
  year = 	 {2025},
  volume = 	 {305},
}

@article{covert2021removing,
  author = {Covert, Ian and Lundberg, Scott and Lee, Su-In},
  title = {{Explaining by Removing: A Unified Framework for Model Explanation}},
  journal = {Journal of Machine Learning Research},
  volume = {22},
  number = {209},
  pages = {1--90},
  year = {2021}
}

@article{kim2026impactvla,
  author = {Kim, Jinwoong and Park, Sangjin},
  title = {{IMPACT-VLA}: Interaction-aware Multimodal Propagation Attribution via Counterfactual Trajectories for Vision-Language-Action Policies},
  journal = {arXiv preprint arXiv:2609.15005},
  year = {2026}
}

@inproceedings{cgp,
  title={{Contact-Grounded Policy: Dexterous Visuotactile Policy with Generative Contact Grounding}},
  author={Zhengtong Xu and Yeping Wang and Ben Abbatematteo and Jom Preechayasomboon and Sonny Chan and Nicholas Colonnese and Amirhossein H. Memar},
  booktitle={Robotics: Science and Systems},
  year={2026}
}

@inproceedings{tactalign,
  title={{TactAlign: Human-to-Robot Policy Transfer via Tactile Alignment}},
  author={Youngsun Wi and Jessica Yin and Elvis Xiang and Akash Sharma and Jitendra Malik and Mustafa Mukadam and Nima Fazeli and Tess Hellebrekers},
  booktitle={Robotics: Science and Systems},
  year={2026}
}

@inproceedings{tactic,
  title={{TACTIC: Tactile and Vision Conditioned Contact-Centric Control for Whole-Arm Manipulation}},
  author={Rishabh Madan and Angchen Xie and Samantha Saak and Andres Blanco and Dohyeok Lee and Sarah Grace Brown and Yunting Yan and Mark Zolotas and Jose Barreiros and Tapomayukh Bhattacharjee},
  booktitle={Robotics: Science and Systems},
  year={2026}
}

@inproceedings{touchguide,
  title={{TouchGuide: Inference-Time Steering of Visuomotor Policies via Touch Guidance}},
  author={Zhemeng Zhang and Jiahua Ma and Xincheng Yang and Xin Wen and Yuzhi Zhang and Boyan Li and Yiran Qin and Jin Liu and Can Zhao and Li Kang and Haoqin Hong and Zhenfei Yin and Philip Torr and Hao Su and Ruimao Zhang and Daolin Ma},
  booktitle={Robotics: Science and Systems},
  year={2026}
}

@inproceedings{vitacformer,
  title={{ViTacFormer: Learning Cross-Modal Representation for Visuo-Tactile Dexterous Manipulation}},
  author={Liang Heng and Haoran Geng and Kaifeng Zhang and Pieter Abbeel and Jitendra Malik},
  booktitle={Robotics: Science and Systems},
  year={2026}
}

@article{univlat,
  title={{Uni-VLaT: Whole-Body Tactile Adaptation of VLA Policies for Humanoid Loco-Manipulation}},
  author={Zihao Wang and Shutong Liu and Siqi Zheng and Liu Cao and Ruoqu Chen and Rundong Liu and Yanchao Yang and Mengdi Xu},
  journal={arXiv preprint arXiv:2609.35450},
  year={2026}
}

@article{dexx,
  title={{Dex-X: Learning Visual-Tactile Dexterous Manipulation From Human Videos with Simulated Interaction}},
  author={Ruoqu Chen and Feixiang Ruan and Liu Cao and Zihao Wang and Botian Xu and Shiqin Tong and Jiajun Liu and Mingzhi Pei and Chenyu Zhang and Wanli Xing and Kaifeng Zhang and Mengdi Xu},
  journal={arXiv preprint arXiv:2609.07747},
  year={2026}
}

@article{openvitac,
  title={{OpenViTac: Learning and Benchmarking Visuo-Tactile Policies in a Unified Sim-and-Real Framework}},
  author={Yifan Wu and Qin Li and Nan Min and Guojin Zhong and Haoyu Zhao and Zhiyuan Li and Houze Xu and Shengqi Xu and Xingyao Lin and Zijie Diao and Zhaoxiang Liu and Shiguo Lian and Shunlin Lu and Shihao Zhao and Ziyi Ye and Zuxuan Wu and Yu-Gang Jiang},
  journal={arXiv preprint arXiv:2610.10384},
  year={2026}
}

@article{vitar,
  title={{ViTaR: Visuo-Tactile Residual Adaptation for Foundation VLA Manipulation}},
  author={Yi Wang and Renjun Wu and Jinyan Liu and Xuesong Li},
  journal={arXiv preprint arXiv:2608.15816},
  year={2026}
}

@article{tacit,
  title={{TACIT: Tactile Contact Supervision for Spatial Attention in Dexterous Manipulation}},
  author={Yanhou Lai and Fucai Zhu and Ruiqiang Wang and Koichi Hashimoto},
  journal={arXiv preprint arXiv:2609.24507},
  year={2026}
}

@article{viewpact,
  title={{ViewPACT: Multi-View Geometric Augmentation and Pose-Action Co-Training for Viewpoint-Robust Manipulation}},
  author={Chenglang Tu and Feng Chen and Ruizhe Liu and Pei Zhou and Binbin Huang and Chen Xu and Yanchao Yang and Yi Ma and Shenghua Gao},
  journal={arXiv preprint arXiv:2611.29068},
  year={2026}
}

@inproceedings{hypertasr,
  title={{HyperTASR: Hypernetwork-Driven Task-Aware Scene Representations for Robust Manipulation}},
  author={Li Sun and Jiefeng Wu and Feng Chen and Ruizhe Liu and Yanchao Yang},
  booktitle={Conference on Robot Learning},
  year={2025}
}

@inproceedings{hypergoal,
  title={{Hyper-GoalNet: Goal-Conditioned Manipulation Policy Learning with HyperNetworks}},
  author={Pei Zhou and Wanting Yao and Qian Luo and Xunzhe Zhou and Yanchao Yang},
  booktitle={Advances in Neural Information Processing Systems},
  year={2025}
}

@article{lee2020,
  title={{Making Sense of Vision and Touch: Learning Multimodal Representations for Contact-Rich Tasks}},
  author={Michelle A. Lee and Yuke Zhu and Peter Zachares and Matthew Tan and Krishnan Srinivasan and Silvio Savarese and Li Fei-Fei and Animesh Garg and Jeannette Bohg},
  journal={IEEE Transactions on Robotics},
  volume={36}, number={3}, pages={582--596}, year={2020}
}

@inproceedings{qi2023,
  title={{General In-hand Object Rotation with Vision and Touch}},
  author={Haozhi Qi and Brent Yi and Sudharshan Suresh and Mike Lambeta and Yi Ma and Roberto Calandra and Jitendra Malik},
  booktitle={Conference on Robot Learning},
  pages={2549--2564}, year={2023}
}

@inproceedings{sferrazza,
  title={{The Power of the Senses: Generalizable Manipulation from Vision and Touch through Masked Multimodal Learning}},
  author={Carmelo Sferrazza and Younggyo Seo and Hao Liu and Youngwoon Lee and Pieter Abbeel},
  booktitle={IEEE/RSJ International Conference on Intelligent Robots and Systems},
  pages={9698--9705}, year={2024}
}

@article{canonical,
  title={{Canonical Representation and Force-Based Pretraining of 3D Tactile for Dexterous Visuo-Tactile Policy Learning}},
  author={Tianhao Wu and Jinzhou Li and Jiyao Zhang and Mingdong Wu and Hao Dong},
  journal={arXiv preprint arXiv:2409.17549},
  year={2024}
}

@article{dexforce,
  title={{DexForce: Extracting Force-Informed Actions from Kinesthetic Demonstrations for Dexterous Manipulation}},
  author={Claire Chen and Zhongchun Yu and Hojung Choi and Mark Cutkosky and Jeannette Bohg},
  journal={IEEE Robotics and Automation Letters},
  doi={10.1109/LRA.2025.3568318}, year={2025}
}

@inproceedings{acp,
  title={{Adaptive Compliance Policy: Learning Approximate Compliance for Diffusion Guided Control}},
  author={Yifan Hou and Zeyi Liu and Cheng Chi and Eric Cousineau and Naveen Kuppuswamy and Siyuan Feng and Benjamin Burchfiel and Shuran Song},
  booktitle={IEEE International Conference on Robotics and Automation},
  year={2025}
}

@inproceedings{factr,
  title={{FACTR: Force-Attending Curriculum Training for Contact-Rich Policy Learning}},
  author={Jason Jingzhou Liu and Yulong Li and Kenneth Shaw and Tony Tao and Ruslan Salakhutdinov and Deepak Pathak},
  booktitle={Robotics: Science and Systems},
  year={2025}
}

@inproceedings{privileged,
  title={{Unifying Distillation and Privileged Information}},
  author={David Lopez-Paz and L{\'e}on Bottou and Bernhard Sch{\"o}lkopf and Vladimir Vapnik},
  booktitle={International Conference on Learning Representations},
  year={2016}
}

@inproceedings{shap,
  title={{A Unified Approach to Interpreting Model Predictions}},
  author={Scott M. Lundberg and Su-In Lee},
  booktitle={Advances in Neural Information Processing Systems},
  year={2017}
}

@inproceedings{chen2026flow,
  author={Yijin Chen and Wenqiang Xu and Zhenjun Yu and Tutian Tang and Yutong Li and Siqiong Yao and Cewu Lu},
  title={{Flow Before Imitation: Learning Dexterous In-hand Manipulation with Dynamic Visuotactile Shortcut Policy}},
  booktitle={IEEE International Conference on Robotics and Automation},
  doi={10.1109/ICRA57385.2026.11696089}, year={2026}
}

@article{xu2026seeing,
  author={Shengqi Xu and Guojin Zhong and Yang Liu and Fanjie Wang and Hu Luo and Hanyu Zhou and Weiyao Zhang and Ziyi Ye and Zuxuan Wu and Yu-Gang Jiang},
  title={{Seeing Touch from Motion: A Unified Modality-Aware Visuo-Tactile Policy with Tactile Motion Correlation}},
  journal={arXiv preprint arXiv:2606.29941}, year={2026}
}

@article{murooka2025tact,
  author={Masaki Murooka and Takahiro Hoshi and Kensuke Fukumitsu and Shimpei Masuda and Marwan Hamze and Tomoya Sasaki and Mitsuharu Morisawa and Eiichi Yoshida},
  title={{TACT: Humanoid Whole-Body Contact Manipulation Through Deep Imitation Learning With Tactile Modality}},
  journal={IEEE Robotics and Automation Letters}, volume={10}, number={8}, pages={7819--7826},
  doi={10.1109/LRA.2025.3580329}, year={2025}
}

@inproceedings{peng2022balanced,
  author={Xiaokang Peng and Yake Wei and Andong Deng and Dong Wang and Di Hu},
  title={{Balanced Multimodal Learning via On-the-Fly Gradient Modulation}},
  booktitle={IEEE/CVF Conference on Computer Vision and Pattern Recognition}, year={2022}
}

@inproceedings{ha2017hypernetworks,
  author={David Ha and Andrew Dai and Quoc V. Le},
  title={{HyperNetworks}}, booktitle={International Conference on Learning Representations}, year={2017}
}

@inproceedings{vaswani2017attention,
  author={Ashish Vaswani and Noam Shazeer and Niki Parmar and Jakob Uszkoreit and Llion Jones and Aidan N. Gomez and {\L}ukasz Kaiser and Illia Polosukhin},
  title={{Attention Is All You Need}},
  booktitle={Advances in Neural Information Processing Systems}, year={2017}
}

@inproceedings{ho2020denoising,
  author={Jonathan Ho and Ajay Jain and Pieter Abbeel},
  title={{Denoising Diffusion Probabilistic Models}},
  booktitle={Advances in Neural Information Processing Systems}, year={2020}
}

@inproceedings{he2016deep,
  author={Kaiming He and Xiangyu Zhang and Shaoqing Ren and Jian Sun},
  title={{Deep Residual Learning for Image Recognition}},
  booktitle={IEEE Conference on Computer Vision and Pattern Recognition}, year={2016}
}

@article{yuan2017gelsight,
  author={Wenzhen Yuan and Siyuan Dong and Edward H. Adelson},
  title={{GelSight: High-Resolution Robot Tactile Sensors for Estimating Geometry and Force}},
  journal={Sensors}, volume={17}, number={12}, pages={2762}, year={2017}, doi={10.3390/s17122762}
}
\clearpage
\onecolumn

\begingroup
\let\section\appendixheading

\section{Utility targets and student predictions}\label{app:labels}
\noindent For each ManiFeel task, we replay the training demonstration closest to the median length, breaking ties by the lower episode index. Each of the 1,812 complete windows contains two observations and a 16-step action horizon. Figure~\ref{fig:profiles} plots centered seven-window means against the second observation's frame index divided by the final frame index. Table~\ref{tab:trace} reports zero-based episode IDs, training epochs, and correlations before smoothing.
\begin{center}
\includegraphics[width=.97\linewidth]{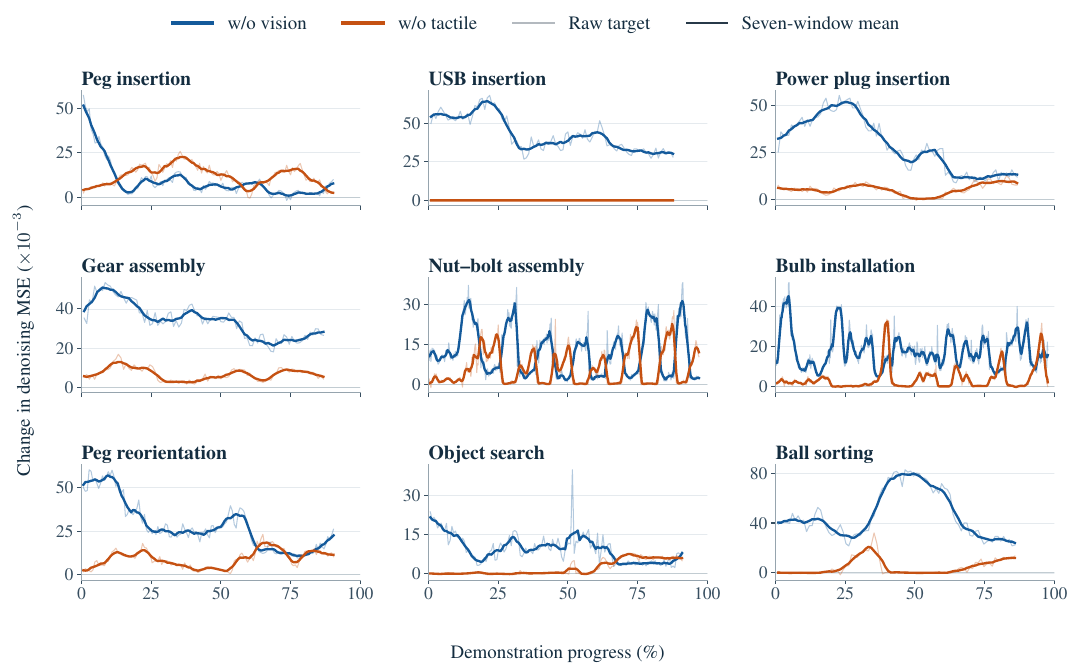}
\captionof{figure}{Sensor utility before and after smoothing on ManiFeel. Thin lines show the change in teacher denoising MSE when masking vision (blue) or touch (orange) relative to full input. Negative values indicate lower error after masking. Thick lines show centered seven-window means.}
\label{fig:teacher}
\end{center}
\begin{center}
\captionof{table}{ManiFeel replay and teacher--student utility correlations (Pearson $r$).}
\label{tab:trace}\apstyle
\begin{tabular*}{\linewidth}{@{}l@{\extracolsep{\fill}}lrrrrrrr@{}}\toprule
Task & Camera & Demos & ID & Windows & Teacher & Student & $r_{\rm vision}$ & $r_{\rm touch}$\\\midrule
Peg insertion & Wrist & 49 & 47 & 130 & 50 & 50 & 0.919 & 0.877\\
USB insertion & Wrist & 49 & 35 & 100 & 100 & 20 & 0.741 & 0.467\\
Power plug insertion & Wrist & 49 & 36 & 91 & 30 & 30 & 0.938 & 0.685\\
Gear assembly & Wrist & 49 & 24 & 92 & 50 & 50 & 0.840 & 0.684\\
Nut--bolt assembly & Wrist & 29 & 15 & 454 & 200 & 50 & 0.928 & 0.879\\
Bulb installation & Wrist & 19 & 4 & 587 & 150 & 50 & 0.879 & 0.911\\
Peg reorientation & Wrist & 49 & 34 & 132 & 50 & 50 & 0.953 & 0.784\\
Object search & Wrist & 49 & 14 & 141 & 50 & 50 & 0.787 & 0.906\\
Ball sorting & Front & 49 & 37 & 85 & 100 & 150 & 0.955 & 0.946\\\bottomrule\end{tabular*}
\end{center}

\subhead{Sensor comparisons.} Across 63,196 single-task training windows, masking touch incurs a larger loss increase than masking vision in 55.0\% of windows in peg insertion, 37.2\% in nut--bolt assembly, 20.3\% in object search, and 2.1\% in ball sorting. In USB insertion the mean absolute tactile utility is $4.29\times10^{-6}$ over 5,098 windows.

\subhead{Training and replay.} We initialize the camera and tactile encoders from the teacher's exponential moving average (EMA) weights. The single-task students use AdamW with a batch size of 8 and an initial learning rate of $8\times10^{-5}$. The first epoch fits the utility predictor. Subsequent epochs use the joint objective in Eq.~(6). We restore the student EMA weights and undo RMS scaling before comparing predictions to teacher targets. USB insertion pools the 5\% and 20\% dropout label sets for its RMS estimates. The wrist-camera students for peg reorientation and object search are used for offline analysis only.
\clearpage
\section{Window alignment in multitask training}\label{app:alignment}
\noindent To isolate the effect of matching utility labels to individual actions, we train two multitask diffusion policies on the same 65,265 windows from 400 ManiFeel demonstrations. The aligned student receives each window's own utility vector. For the shuffled student, we permute whole vectors across windows within each task (seed 20261109). This preserves the joint distribution of sensor utilities within each task. In ball sorting, for example, a window in which the gripper approaches a ball can now receive the utility vector measured as the fingers close around it.

Each vector contains nine utilities for three cameras, two fingertips, proprioception, language, and the full visual and tactile groups. Both students use the same teacher, training seed (42), batch size (32), and utility loss weight (0.05). We evaluate both policies from the same 100 initial states per task using exponential moving averages of their weights. To estimate uncertainty at epoch 400, we resample 100 paired outcomes with replacement within each task for 20,000 bootstrap replicates.

\begin{center}
\captionof{table}{ManiFeel multitask success rates (\%) with aligned and shuffled utility labels at epoch 400.}\label{tab:mt}\apstyle
\begin{tabular*}{\linewidth}{@{}l@{\extracolsep{\fill}}rrr@{}}\toprule
Task & Aligned & Shuffled & Difference (points)\\\midrule
Peg insertion & 19 & 14 & $+5$\\
USB insertion & 12 & 8 & $+4$\\
Power plug insertion & 20 & 21 & $-1$\\
Gear assembly & 20 & 16 & $+4$\\
Nut--bolt assembly & 46 & 33 & $+13$\\
Bulb installation & 55 & 38 & $+17$\\
Peg reorientation & 56 & 46 & $+10$\\
Object search & 98 & 95 & $+3$\\
Ball sorting & 94 & 87 & $+7$\\
\midrule
Mean & \textbf{46.67} & 39.78 & $+6.89$\\\bottomrule
\end{tabular*}
\end{center}

\noindent At epoch 400, the aligned policy succeeds in 420 of 900 trials, compared with 358 for the shuffled policy (Table~\ref{tab:mt}). The gain in mean success is 6.89 percentage points (95\% paired bootstrap interval, 4.11 to 9.78). This advantage emerges later in training. At epochs 20, 50, and 100, the shuffled policy leads by 0.67 to 1.22 points. By epoch 400, alignment improves success on eight of nine tasks, with the largest gains in bulb installation (38\% to 55\%) and nut--bolt assembly (33\% to 46\%).

\bigskip
\section{Measuring the two utility pathways}\label{app:fusion}
\noindent We replay the single-task windows of Table~\ref{tab:trace} with frozen weights. For each demonstration, the reference $u_{\mathrm{ref}}$ is the temporal mean of both normalized predictions. We evaluate $(u_q,u_f)$ with the current prediction in both branches, with $u_q$ or $u_f$ replaced by $u_{\mathrm{ref}}$, and with both replaced. The observation tokens and context are identical across the four passes for a given window.

\begin{center}
\captionof{table}{Changes in attention, sensor tokens, and action conditioning with utility fixed to its demonstration mean (\%).}\label{tab:path}\apstyle
\begin{tabular*}{\linewidth}{@{}l@{\extracolsep{\fill}}rrrrrrr@{}}\toprule
&\multicolumn{2}{c}{Attention}&\multicolumn{2}{c}{Token change}&\multicolumn{3}{c}{Condition change}\\
\cmidrule(lr){2-3}\cmidrule(lr){4-5}\cmidrule(lr){6-8}
Task & Query & FiLM & Vision & Touch & Query & FiLM & Both\\\midrule
Peg insertion & 0.97 & 0.38 & 2.78 & 7.06 & 1.63 & 2.75 & 3.07\\
USB insertion & 0.21 & 0.01 & 0.08 & 0.18 & 0.23 & 0.05 & 0.23\\
Power plug insertion & 2.82 & 0.27 & 2.50 & 1.94 & 3.86 & 1.76 & 4.50\\
Gear assembly & 0.85 & 0.09 & 1.20 & 1.27 & 1.11 & 0.88 & 1.56\\
Nut--bolt assembly & 2.50 & 0.04 & 0.42 & 0.53 & 1.81 & 0.18 & 1.83\\
Bulb installation & 1.95 & 0.02 & 0.21 & 0.47 & 1.31 & 0.10 & 1.33\\
Peg reorientation & 2.12 & 0.44 & 5.27 & 3.22 & 2.66 & 2.57 & 3.85\\
Object search & 3.19 & 0.27 & 1.98 & 2.49 & 3.29 & 1.04 & 3.51\\
Ball sorting & 4.71 & 0.56 & 5.92 & 8.89 & 4.56 & 3.13 & 5.47\\\midrule Mean &2.15&0.23&2.26&2.90&2.27&1.38&2.82\\\bottomrule\end{tabular*}
\end{center}

\noindent Table~\ref{tab:path} reports attention shifts as total variation distances. For each head, we compute $\frac12\sum_m|A_m^{\rm full}-A_m^{\rm fixed}|$ over the three tokens. Token changes divide the norm of the difference by the FiLM-fixed token norm. For the final conditioning vector, we divide by the full vector norm after normalization and the feed-forward block. We average windows within each demonstration, then give each task equal weight. Fixing the query input changes attention more in all nine examples. Fixing the query input also changes the final conditioning vector more in eight demonstrations. Peg insertion is the exception.
\clearpage
\section{Visual and tactile sensitivity}\label{app:maps}
\noindent Before computing sensitivity maps, we select 31 windows from nine demonstrations based on visible scenes and contact imprints. For the final conditioning vector $y$, the sensitivity of input pixel $p$ is $S(p)=\|\partial y/\partial x_p\|_F$. We differentiate all 256 coordinates with respect to the three color channels of each pixel. We visualize representation gradients as in HyperTASR~\cite{hypertasr}. We hold the context, query, and FiLM parameters fixed during differentiation. Gradients flow through the sensor encoder, modulated tokens, key and value projections, attention and output layers.
\begin{center}
\includegraphics[width=.89\linewidth]{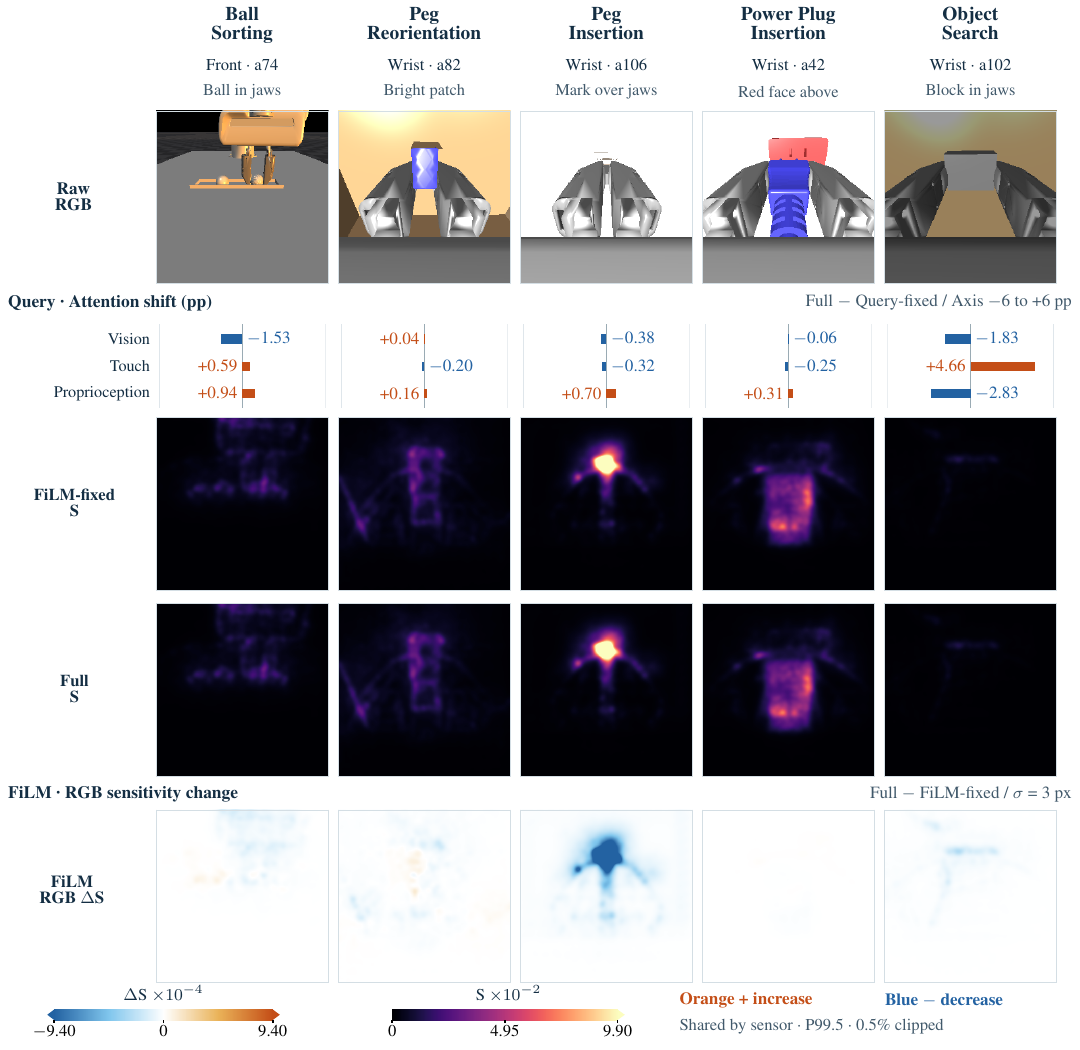}
\captionof{figure}{How utility affects visual processing. Bars show attention shifts in percentage points when the query uses current utility instead of its demonstration mean. The next two rows compare the same utility inputs to FiLM on a shared sensitivity scale. The last row shows increases (orange) and decreases (blue) in sensitivity to RGB pixels. $a$ denotes frame index.}
\label{fig:visionapp}
\end{center}
\noindent We compute gradients for both input frames and plot the current frame. In Fig.~\ref{fig:fusion}b, we smooth $|S_{\rm full}-S_{\rm fixed}|$ with a Gaussian ($\sigma=3$ pixels) and scale each map by its 99.5th percentile. Here and in Appendix~\ref{app:contact}, we smooth each sensitivity map before subtraction and use pooled 99.5th-percentile limits within each modality. For the examples in Fig.~\ref{fig:fusion}b, we divide the sum of absolute changes in tactile sensitivity by the sum of sensitivities with utility fixed. The relative changes are 4.03\% in ball sorting (frame 30), 1.18\% in peg reorientation (frame 3), and 4.42\% in object search (frame 79). We compute statistics on unsmoothed data. Across all 31 current frames, the maximum total variation distance between unit-mass maps is 0.0061 for vision and 0.0130 for touch.
\clearpage
\section{Tactile observations during manipulation}\label{app:contact}
\begin{center}
\includegraphics[width=.72\linewidth]{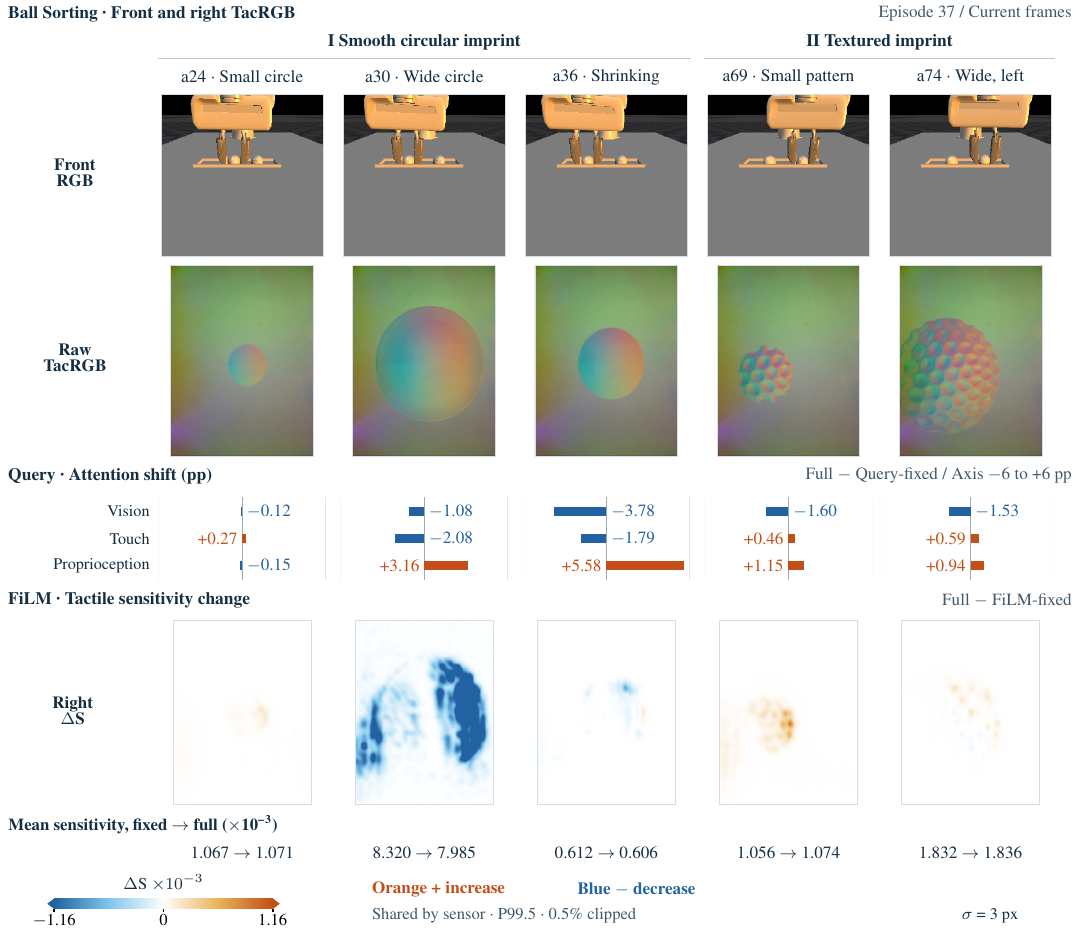}
\captionof{figure}{In ball sorting, the strongest changes in tactile sensitivity follow the contact imprint. Relative to mean utility over the demonstration, bars show query-induced attention shifts in percentage points and maps show how FiLM increases (orange) or decreases (blue) sensitivity to tactile pixels.}
\label{fig:ballapp}
\end{center}
\begin{center}
\includegraphics[width=.99\linewidth]{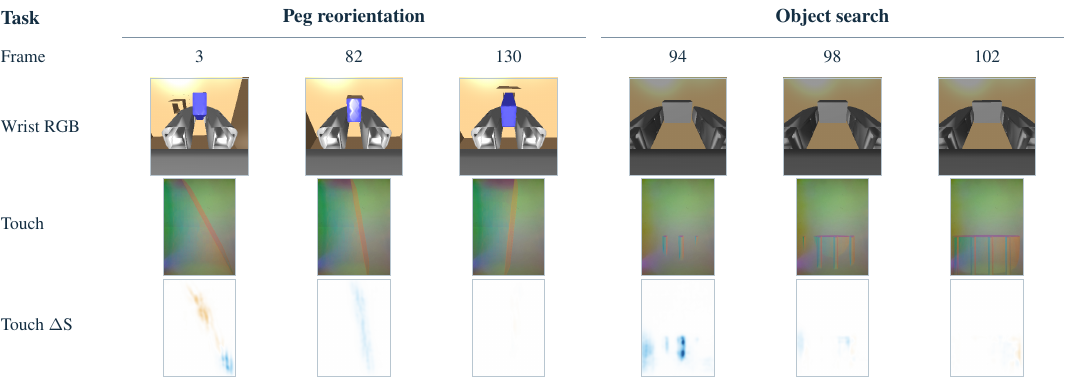}
\captionof{figure}{Changes in tactile sensitivity follow a rotating edge in peg reorientation and a widening contact in object search. Orange and blue show increases and decreases when FiLM uses current utility instead of its demonstration mean. All six maps share a scale.}
\end{center}
\noindent We inspect synchronized right-fingertip images and adjacent frames alongside depth and force measurements. In ball sorting at frame 30, tactile sensitivity falls by 4.03\% while its centroid moves by just 0.022 pixels. In peg reorientation at frame 3, sensitivity increases along part of the diagonal edge and decreases along another. Its signed mean changes by 0.15\%, while the mean absolute difference relative to baseline is 1.18\%.

For USB insertion in Fig.~\ref{fig:profiles}, we measure the fraction of right-fingertip pixels that differ from the initial image by more than $5/255$ in any RGB channel. The median is 2.22\% across frames, with a peak of 29.56\% near the end.
\clearpage
\section{Grip force on Tabero}\label{app:force}
\noindent Table~\ref{tab:tabero} uses published Field+FS results and UViP checkpoints at 20,000 steps for Gentle and 10,000 for Firm. The 50 starts per object include ten used for checkpoint selection. For Fig.~\ref{fig:force}, we rerun Field+FS at step 49,999 and UViP at step 10,000 under both instructions on starts 10--19 per object, excluding all selection states.

\subhead{Simulation and control.} We use Isaac Sim 5.1 and Isaac Lab 2.3 with the minicase sensors, a load coefficient of 0.9, and a contact threshold of 1\,N. Physics runs at 60\,Hz and control at 20\,Hz. Each inference uses ten denoising steps and executes the first ten of 50 predicted actions. Episodes end after eight consecutive steps meeting the task criterion or 300 control steps.

\subhead{Force measurement.} We apply exponential smoothing to the sum of absolute fingertip normal forces (new sample weight 0.2). For each episode and each third by step count, we average over steps, then starts and objects (Table~\ref{tab:force}).
\begin{center}
\captionof{table}{Mean grip force (N) on Tabero by object and by third of the episode. $\Delta$ denotes UViP minus Field+FS.}\label{tab:force}\apstyle\renewcommand{\arraystretch}{1.07}
\begin{tabular*}{\linewidth}{@{}l@{\extracolsep{\fill}}rrrrrr@{}}\toprule
&\multicolumn{3}{c}{Gentle}&\multicolumn{3}{c}{Firm}\\
\cmidrule(lr){2-4}\cmidrule(lr){5-7}
Object & Field+FS & Field+FS + UViP & $\Delta$ & Field+FS & Field+FS + UViP & $\Delta$\\\midrule
Alphabet soup & 6.37 & 10.60 & $+4.23$ & 44.62 & 45.25 & $+0.63$\\
Cream cheese & 1.58 & 6.63 & $+5.05$ & 21.73 & 20.75 & $-0.98$\\
Salad dressing & 0.78 & 5.49 & $+4.72$ & 5.85 & 7.61 & $+1.76$\\
BBQ sauce & 0.16 & 0.07 & $-0.09$ & 4.02 & 4.19 & $+0.17$\\
Tomato sauce & 4.58 & 8.58 & $+4.00$ & 26.19 & 21.26 & $-4.93$\\
Butter & 0.55 & 7.62 & $+7.07$ & 18.53 & 21.67 & $+3.14$\\
Milk & 2.77 & 11.13 & $+8.36$ & 27.37 & 28.82 & $+1.45$\\
Chocolate pudding & 0.57 & 14.10 & $+13.53$ & 31.09 & 30.81 & $-0.28$\\
Orange juice & 1.14 & 5.83 & $+4.69$ & 19.64 & 23.68 & $+4.03$\\
\midrule
All objects & 2.06 & 7.78 & $+5.73$ & 22.12 & 22.67 & $+0.55$\\
\midrule
First third & 0.45 & 0.40 & $-0.05$ & 0.05 & 0.60 & $+0.55$\\
Middle third & 1.65 & 9.14 & $+7.49$ & 29.96 & 30.85 & $+0.89$\\
Final third & 4.09 & 13.90 & $+9.81$ & 36.54 & 36.83 & $+0.29$\\
\bottomrule\end{tabular*}
\end{center}

\noindent We compute differences before rounding. For Fig.~\ref{fig:force}, we resample ten starts per object with replacement, keeping all four conditions paired. Across 10,000 replicates (seed 20261213), the 2.5th and 97.5th percentiles give 95\% intervals of $[4.52,6.95]$\,N for Gentle and $[-1.08,2.18]$\,N for Firm.

\bigskip
\section{Real-world evaluation and success criteria}\label{app:hardware}
\noindent Each policy uses 50 demonstrations per task. We run 20 trials per policy and task under matched conditions and score each trial as a success or failure. The rates in Table~\ref{tab:hardware} give the fraction of successful trials, with each task weighted equally in the mean.

\subhead{AgileX PiPER dual arms.} We compare DP, RDP, and UViP on each of the four tasks in Fig.~\ref{fig:hardware}a--d.

\medskip\noindent\textit{(a) Ball sorting.} The robot picks the balls from a tray and sorts them into two cups. We check where each ball lands after release. The trial succeeds when each ball is in its assigned cup.

\medskip\noindent\textit{(b) Potato-chip transfer.} The gripper picks up a chip from the table and transfers it to a plate. A successful transfer leaves the chip on the plate in one piece after release.

\medskip\noindent\textit{(c) LEGO assembly.} The robot picks up the loose brick, aligns it with the target brick on the baseplate, and presses down. The studs must engage so that the two bricks are fastened together.

\medskip\noindent\textit{(d) Bimanual wiping.} One arm holds the rim of the plate while the other moves a sponge across the marked area. We check that the plate stays in place during wiping and that the sponge removes the visible marks.

\subhead{G1 humanoid.} We evaluate the original policy and UViP with and without tactile input. All four variants use the same criteria for the two tasks in Fig.~\ref{fig:hardware}e--f.

\medskip\noindent\textit{(e) Desk sweeping.} The tape on the desk marks the target line. The robot must sweep every object across the line. All objects must finish on the far side and remain on the tabletop.

\medskip\noindent\textit{(f) Basket loading.} A person places objects into the basket while G1 supports it. The robot must maintain its grasp as the load increases and allow the person to take the basket back when loading ends.

\endgroup

\end{document}